# LUMINA: Auditable Spatial Registration and Landmark Refinement for Multimodal Human Tissue Microarrays

Brian Isett
*Department of Medicine*
*University of Pittsburgh School of Medicine*
*UPMC Hillman Cancer Center*
Pittsburgh, USA
isettb@upmc.edu

Christopher Deitrick
*Department of Medicine*
*University of Pittsburgh School of Medicine*
*UPMC Hillman Cancer Center*
Pittsburgh, USA
cld100@pitt.edu

Jie Chen
*Department of Medicine*
*University of Pittsburgh School of Medicine*
*UPMC Hillman Cancer Center*
Pittsburgh, USA
chenj31@upmc.edu

Rose Doerfler
*Department of Medicine*
*University of Pittsburgh School of Medicine*
*UPMC Hillman Cancer Center*
Pittsburgh, USA
doerflerr@upmc.edu

Riley Santiago
*Department of Medicine*
*University of Pittsburgh School of Medicine*
*UPMC Hillman Cancer Center*
Pittsburgh, USA
santiagor2@upmc.edu

Rong Xia
*Department of Pathology*
*NYU Grossman School of Medicine*
*NYU Langone Health*
New York, NY
rong.xia@nyulangone.org

Jingyue Tao
*Fulbright College of Arts & Sciences,*
*University of Arkansas*
Fayetteville, AR, 72703
jtao@uark.edu

Qiangqiang Gu*
*Hillman Cancer Center, University of Pittsburgh Medical Center*
Pittsburgh, USA
qug14@pitt.edu
*Correspondence

Riyue Bao*
*Department of Medicine*
*University of Pittsburgh*
*UPMC Hillman Cancer Center*
Pittsburgh, USA
rib37@pitt.edu
*Correspondence

***Abstract*—Spatially resolved profiling of human tissue microarrays (TMAs) relies on registering serial multiplex immunofluorescence (mIF) and immunohistochemistry (IHC) sections to a common reference. In batch processing, however, automated registration may fail, producing complete outputs while displacing individual sections and compromising cross-marker comparisons. We developed LUMINA, an open-source end-to-end framework that standardizes core preparation, provides automated registration, quantifies pair-level spatial correspondence, and supports interactive refinement using user-selected landmarks. We evaluated 3,222 image pairs from two independent head and neck TMA collections. Median bidirectional nearest-neighbor root mean square (RMS) cell-centroid distance decreased after automated rigid registration in both collections. We flagged RMS increases exceeding an exploratory threshold of 2 micrometers. IHC pairs with fewer than 500 detected cells in either section were flagged 7.72 times as often as those with at least 500 in both (95% CI, 6.33-9.48). Requiring at least 500 cells per section retained all 279 mIF pairs and 2,624 IHC pairs from 656 of 724 fully scored cores. After screening, RMS distances decreased in 94.3% of mIF and 73.7% of IHC pairs, with 96.4% and 92.6%, respectively, remaining unflagged. Among 131 flagged IHC cores, 97 (74.0%) had only one flagged stain. Retrospectively, 19 mIF pairs of high RMS distances from the automated process were subject to manual inspection using landmark-based refinement, yielding improved performance in 16 of 19 (84.2%) pairs. Together, these findings demonstrate the utility of LUMINA for scalable spatial profiling of human TMAs by automating registration and directing manual review to potential misalignments before transferring marker signals across serial tissue sections.**

## I. INTRODUCTION

Serial-section multiplex immunofluorescence (mIF) and single-plex immunohistochemistry (IHC) are foundational tools in translational pathology, enabling investigators to map diverse cellular phenotypes and signaling pathways across large patient cohorts assembled into tissue microarrays (TMAs) [1]. Integrating measurements across consecutive sections requires accurate spatial co-registration to a shared reference coordinate system so that investigators can compare corresponding tissue compartments across stains.

Substantial progress has been made in automated histological registration. The ANHIR challenge benchmarked non-rigid whole-slide registration against anatomical landmarks [2], VALIS formalized automated alignment and annotation transfer across multi-gigapixel whole-slide image series [3], and COEXIST addressed coordinated single-cell integration across serial multiplexed tissue images [4]. High-throughput TMA studies, however, pose a distinct challenge. A single TMA cohort may comprise hundreds of discrete tissue cores, each contributing one or more independent stain-to-reference alignments. A pipeline can write all output images and transformed coordinates without reporting an error, even when an individual section has shifted partially or completely outside the reference field.

LUMINA (Linking and Unifying Multimodal Images of tissue through spatial Navigation and Alignment) is an open-

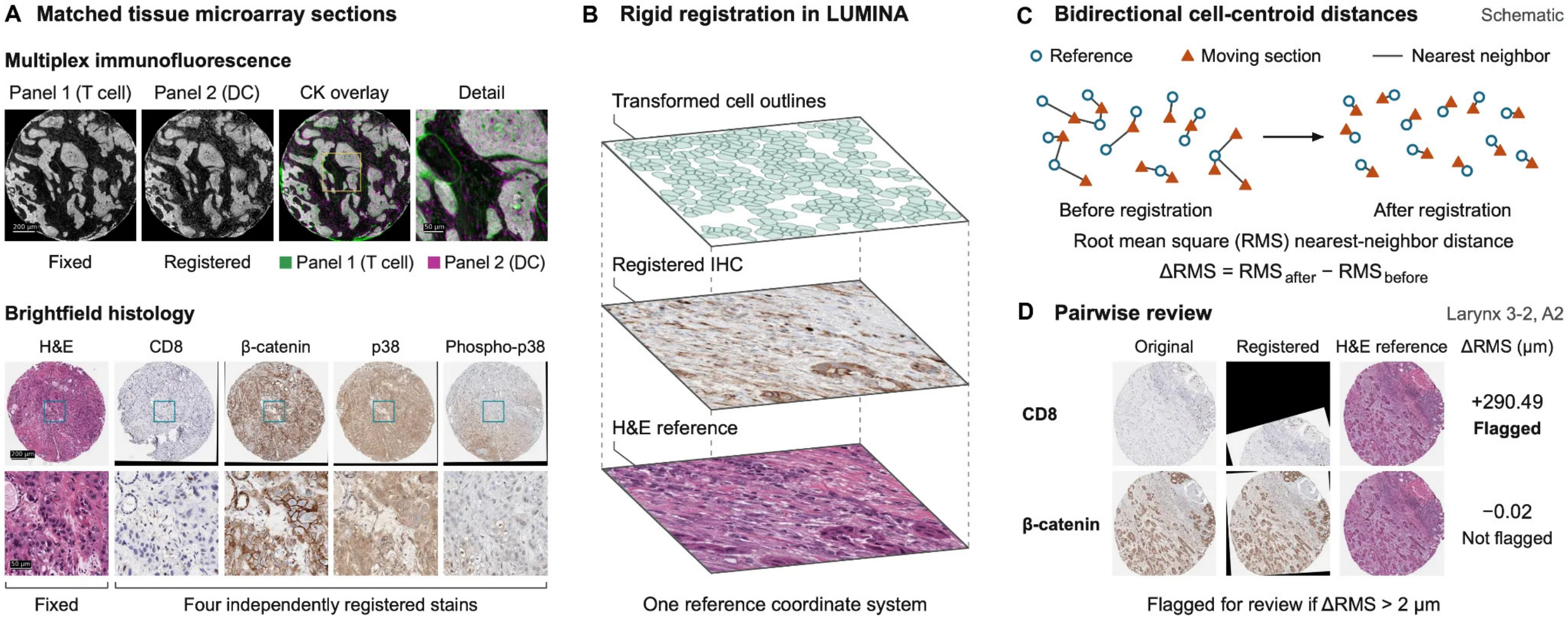

**Fig. 1. Overview of the LUMINA registration and evaluation workflow.** (**A**) Representative serial sections from mIF and IHC collections. Pan-cytokeratin (PanCK) overlays show the reference T cell (green) and registered dendritic cell (DC, magenta) panels. Boxes indicate enlarged regions. (**B**) Rigid registration maps the moving image and cell outlines to a common reference coordinate system. (**C**) Bidirectional nearest-neighbor cell-centroid distances before and after registration. (**D**) CD8 and β-catenin registration within the same core, illustrating stain-specific discrepancies. Image pairs with ΔRMS >2 µm were flagged for review.

sourc e framework for assessing registration at the level of each image pair (**Fig. 1**). It links changes in cell-centroid distances to the corresponding images and supports reassessment after landmark-based refinement. We examined how often centroid distances increased after rigid registration, whether these increases were concentrated in images with few detections, and how often they affected a single stain within a core.

## II. Materials and Methods

### *A. Tissue collections and study design*

This study was conducted in accordance with protocols approved by the University of Pittsburgh Institutional Review Board. We analyzed tumor and normal tissue from two independent collections of human head and neck TMAs from institutional biobanks. Serial sections were matched by array identifier and grid position. The first collection included three oral cavity (OC) arrays (OC8-1, 8-2, and 9-2) stained for mIF and imaged on a Vectra Polaris system. Each core contributed a dendritic cell (DC) panel paired with the T cell reference panel. Both panels included DAPI for nuclear staining and pan-cytokeratin (PanCK) for epithelial cell identification. The second collection included two laryngeal (Larynx3-2, 6-2) and four OC arrays (OC2, 3, 5, 6) stained individually for CD8, β-catenin, p38, and phospho-p38 by IHC; each stain was independently registered to the corresponding hematoxylin and eosin (H&E) section. Tissue processing and staining were automated ensuring technical consistency, and cells were segmented using modality-specific StarDist models. We required valid measurements before/ after registration for paired analyses, and measurements for all four stains for within-core comparisons.

### *B. Core preparation and rigid registration*

Brightfield cores were cropped in QuPath [5] with cell outlines recorded relative to each crop origin. Pixel sizes were 0.4967 µm for mIF and 0.2517 µm for brightfield images. We configured wsireg [6] for 8-bit conversion, image-specific rotations, and fivefold downsampling. For mIF, we enhanced DAPI and PanCK contrast in the T cell reference panel, retained the default DC channels, and inverted DC image intensities. For brightfield images, we inverted H&E and IHC image intensities. Because pixel sizes matched within each pair, we restricted registration to in-plane rotation and translation to preserve tissue geometry. Each rigid transformation mapped the moving image and its corresponding cell polygons to the reference coordinate system.

### *C. Pairwise spatial correspondence*

We represented each single-ring cell polygon by its area centroid. Baseline coordinates used coincident crop origins and the specified pixel sizes. Registered coordinates used OME-TIFF pixel spacing. Paired scoring required compatible reference and output spacing and unchanged cell counts. We retained centroids outside the reference field. Before and after registration, we identified each centroid’s nearest neighbor in the opposite section in both directions. We pooled squared Euclidean distances, divided by the combined number of detections, and took the square root to compute the root mean square (RMS) distance. Multiple cells could share a neighbor. We defined ΔRMS as registered minus baseline RMS distance. A negative value indicated a decrease. We selected ΔRMS >2 µm as an exploratory criterion for review and examined alternative thresholds of 1 and 5 µm. We further compared IHC flag rates between fully scored cores (all four stains scorable) and partially scored cores (one to three stains scorable).

### *D. Cell count quality control and statistical analysis*

We examined flag rates by TMA and the smaller cell count per image pair (<100, 100-499, 500-999, 1,000-2,999, and ≥3,000 cells). For quality control (QC), we evaluated minimum cell-count thresholds of 100, 250, 500, 750, 1,000, 1,500, and 3,000 cells per section and corresponding core retention as well as pairwise flag rates. Pair-level QC required both sections to meet the threshold, and core-level QC required the H&E and all four IHC sections to meet the threshold. For IHC, we estimated

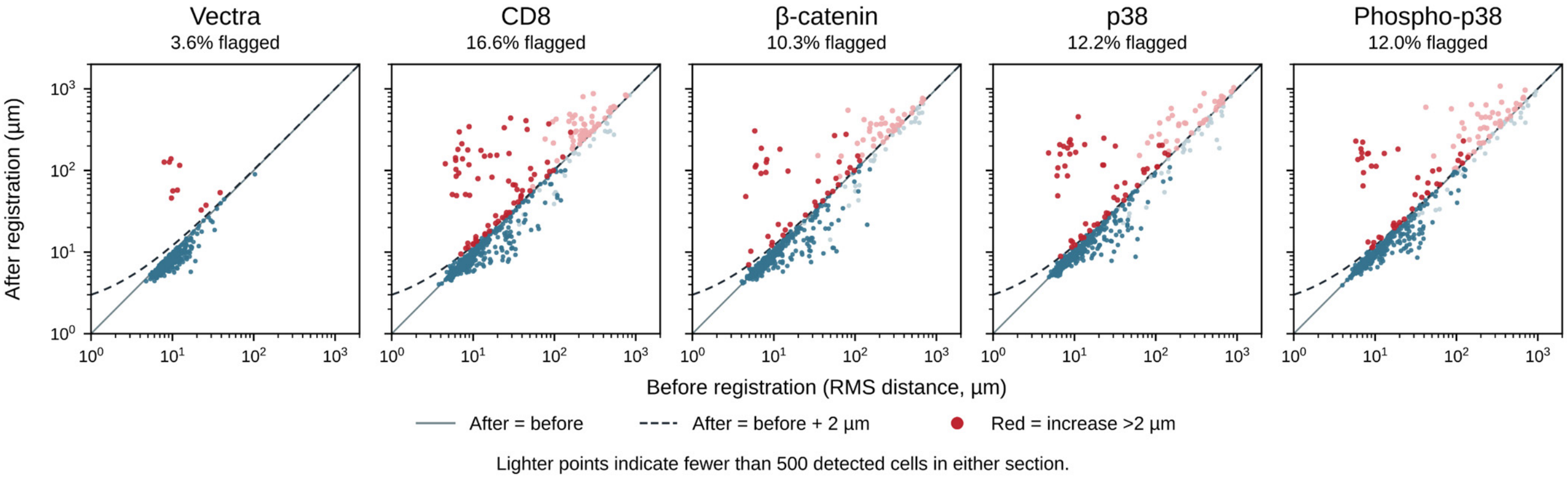

**Fig. 2. Cell-centroid RMS distance before and after automated rigid registration.** All scorable pairs are shown on logarithmic axes. Solid and dashed lines indicate ΔRMS = 0 and +2 µm, respectively. Red points and percentages indicate flagged pairs. Percentages show flag rates before cell-count QC. Pale points denote <500 detections in either section.

TABLE I. LUMINA REGISTRATION PERFORMANCE BEFORE AND AFTER CELL-COUNT QC

| Analysis population* | Image pairs, n | Median RMS before → after (µm) | Lower RMS, n (%) (ΔRMS <0) | Flagged, n (%) (ΔRMS >2 µm) | Unflagged, n (%) (ΔRMS ⩽2 µm) |
|---|---|---|---|---|---|
| A. All scorable image pairs | | | | | |
| mIF | 279 | 9.69 → 7.74 | 263 (94.3%) | 10 (3.6%) | 269 (96.4%) |
| IHC | 2,943 | 8.89 → 8.53 | 2,065 (70.2%) | 376 (12.8%) | 2,567 (87.2%) |
| B. Image pairs passing cell-count QC | | | | | |
| mIF | 279 | 9.69 → 7.74 | 263 (94.3%) | 10 (3.6%) | 269 (96.4%) |
| IHC | 2,642 | 8.43 → 8.08 | 1,946 (73.7%) | 200 (7.6%) | 2,442 (92.4%) |
| C. IHC pairs from fully scored cores | | | | | |
| Before cell-count QC (724 cores) | 2,896 | 8.80 → 8.45 | 2,049 (70.8%) | 346 (11.9%) | 2,550 (88.1%) |
| After cell-count QC (656 cores) | 2,624 | 8.40 → 8.05 | 1,934 (73.7%) | 195 (7.4%) | 2,429 (92.6%) |
| *CD8* | *656* | *8.59 → 8.03* | *486 (74.1%)* | *67 (10.2%)* | *589 (89.8%)* |
| *β-catenin* | *656* | *7.52 → 7.18* | *500 (76.2%)* | *36 (5.5%)* | *620 (94.5%)* |
| *p38* | *656* | *9.09 → 8.71* | *483 (73.6%)* | *50 (7.6%)* | *606 (92.4%)* |
| *Phospho-p38* | *656* | *8.46 → 8.28* | *465 (70.9%)* | *42 (6.4%)* | *614 (93.6%)* |

* ΔRMS denotes RMS distance after registration minus baseline RMS distance. Fully scored IHC cores had valid measurements for all four stains. Cell-count QC required ≥500

the flag rate ratio comparing pairs with <500 versus ≥500 cells based on the smaller cell count. We calculated the 95% percentile bootstrap confidence interval (CI) by resampling whole cores with replacement within each TMA for 20,000 replicates, preserving within-core correlations.

### *E. Landmark-based review in LUMINA*

Reviewers mark corresponding tissue features (landmarks) in the moving and reference images. The LUMINA-viewer is available both as Python scripts and as a HTML-based application agnostic to operational systems, which fits an affine transformation by least squares using at least three noncollinear landmark pairs and exports the transformation as a JSON file. LUMINA then applies the correction to the registered centroids and recomputes the bidirectional RMS distances to compare with those of the automated process.

## III. RESULTS

### *A. Description of analysis levels and paired measurements*

We evaluated registration performance at two levels. At the image-pair level, we quantified changes in spatial correspondence before and after automated registration for each pair with valid measurements. At the within-core level, we examined whether registration discrepancies affected individual or multiple stains within the same tissue core. The latter analysis required valid measurements for all four IHC stains. In this study, we generated paired RMS distance measurements before and after automated rigid registration for 3,222 image pairs, including 279 mIF and 2,943 IHC pairs, for the pair-level analysis. Of the 744 IHC cores with four registered stains, 724 (97.3%) had valid measurements for all four stains and contributed 2,896 image pairs to the within-core analysis. Because serial tissue sections differ in cellular composition and morphology, residual cell-centroid distances are expected even following accurate anatomical alignment. We therefore evaluated changes in RMS distance relative to baseline (ΔRMS) rather than imposing an absolute distance threshold.

### *B. Registration performance across pairs and modalities*

For each collection, we calculated median RMS distances before and after registration and the proportion of image pairs with decreased RMS distance (ΔRMS <0). Median RMS distance decreased from 9.69 to 7.74 µm for mIF and from 8.89 to 8.53 µm for IHC following automated rigid registration (**Table I, section A**). RMS distance decreased in 263 of 279 mIF pairs (94.3%) and 2,065 of 2,943 IHC pairs (70.2%). Using an exploratory threshold of ΔRMS >2 µm, we flagged 10 mIF pairs (3.6%) and 376 IHC pairs (12.8%) for review prior to filtering by the number of detected cells per section (**Fig. 2**).

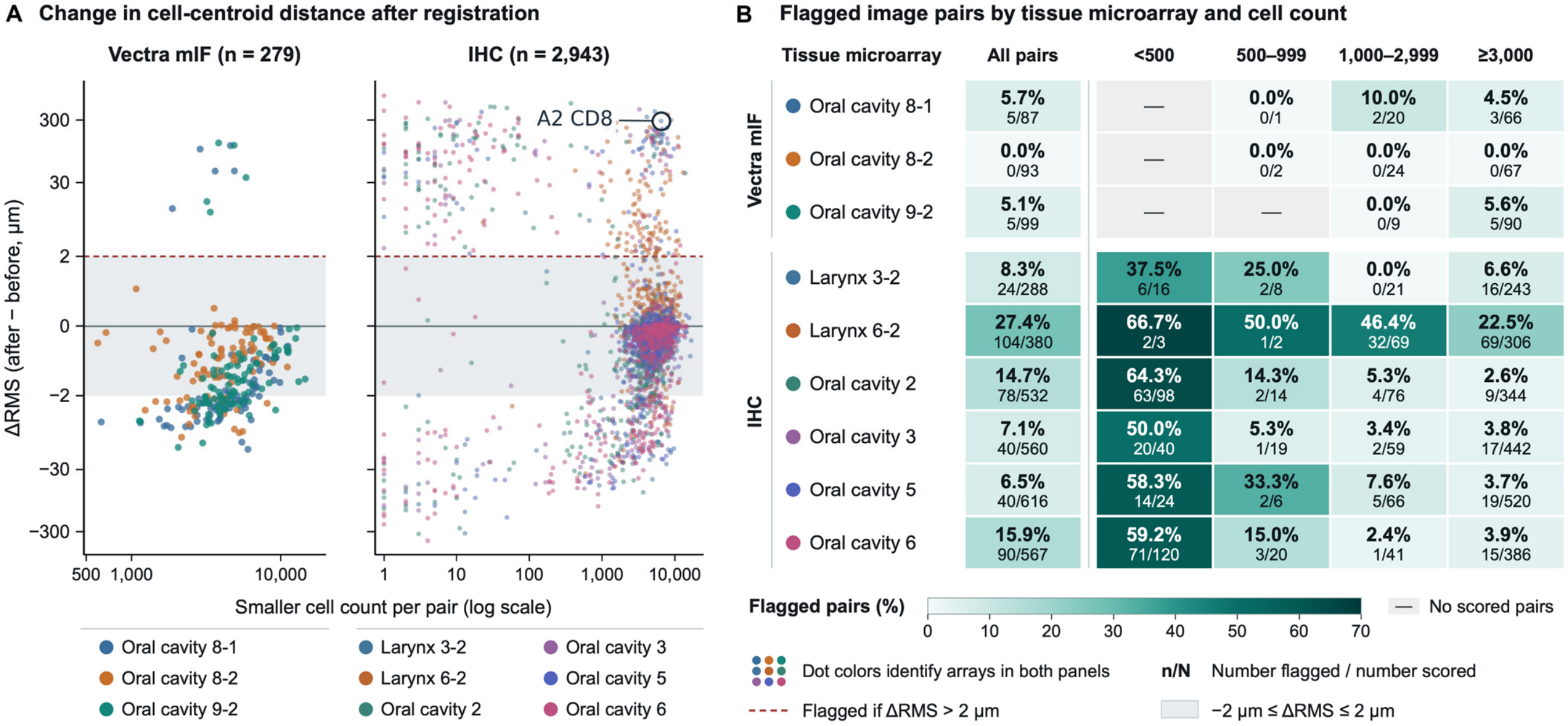

| | Tissue microarray | All pairs | <500 | 500–999 | 1,000–2,999 | ≥3,000 |
|---|---|---|---|---|---|---|
| Vectra mIF | Oral cavity 8-1 | **5.7%** 5/87 | — | **0.0%** 0/1 | **10.0%** 2/20 | **4.5%** 3/66 |
| | Oral cavity 8-2 | **0.0%** 0/93 | — | **0.0%** 0/2 | **0.0%** 0/24 | **0.0%** 0/67 |
| | Oral cavity 9-2 | **5.1%** 5/99 | — | — | **0.0%** 0/9 | **5.6%** 5/90 |
| IHC | Larynx 3-2 | **8.3%** 24/288 | **37.5%** 6/16 | **25.0%** 2/8 | **0.0%** 0/21 | **6.6%** 16/243 |
| | Larynx 6-2 | **27.4%** 104/380 | **66.7%** 2/3 | **50.0%** 1/2 | **46.4%** 32/69 | **22.5%** 69/306 |
| | Oral cavity 2 | **14.7%** 78/532 | **64.3%** 63/98 | **14.3%** 2/14 | **5.3%** 4/76 | **2.6%** 9/344 |
| | Oral cavity 3 | **7.1%** 40/560 | **50.0%** 20/40 | **5.3%** 1/19 | **3.4%** 2/59 | **3.8%** 17/442 |
| | Oral cavity 5 | **6.5%** 40/616 | **58.3%** 14/24 | **33.3%** 2/6 | **7.6%** 5/66 | **3.7%** 19/520 |
| | Oral cavity 6 | **15.9%** 90/567 | **59.2%** 71/120 | **15.0%** 3/20 | **2.4%** 1/41 | **3.9%** 15/386 |

**Fig. 3. Registration performance increased with higher cell counts per core.** (**A**) Change in RMS distance following automated rigid registration by the smaller cell count per image pair. Cell counts are shown on logarithmic axes with different ranges for mIF and IHC. The ΔRMS axis uses a symmetric logarithmic scale. Shading indicates ±2 μm. The horizontal dashed lines indicate the exploratory flag threshold (+2 μm), respectively. The circled CD8 pair is shown in **Fig. 1D**. (**B**) Proportion of flagged image pairs by tissue microarray and cell-count category before QC. Numbers indicate flagged/scorable pairs. Colors identifying individual arrays are consistent across panels.

Across individual IHC stains, flag rates ranged from 10.3% for β-catenin to 16.6% for CD8. Alternative ΔRMS thresholds of 1 and 5 μm yielded flag rates of 3.9% and 3.6% for mIF and 14.9% and 10.5% for IHC, respectively. Of interest, among fully scored IHC cores, 346 of 2,896 pairs (11.9%) were flagged, compared with 30 of 47 pairs (63.8%) among partially scored cores. All 47 pairs from partially scored cores contained fewer than 100 detected cells in both sections. These observations prompted us to examine the association between cell detection counts and registration performance and to explore a minimum cell-count criterion for performance evaluation, and to potentially further reduce the number of cores nominated for manual inspection downstream.

## C. *Association between cell counts and performance*

Among IHC image pairs, flag rates decreased with increasing numbers of detected cells, from 58.5% to 15.9%, 13.3%, and 6.5% across the four cell-count categories (<500, 500-999, 1,000-2,999, and ≥3,000 cells, respectively), based on the smaller cell count per pair (**Fig. 3A-B**). Within the lowest category, flag rates were 63.9% for pairs with fewer than 100 detected cells and 30.6% for those with 100-499 cells. Pairs with fewer than 500 detected cells in either section were 7.72 times as likely to be flagged for review as those with at least 500 detected cells in both sections (176/301 [58.5%] vs. 200/2,642 [7.6%], 95% CI, 6.33-9.48). Among the 724 fully scored IHC cores, requiring at least 500 detected cells per section retained 656 cores, and yielded a pairwise flag rate of 7.4%, compared with 11.9% before filtering (**Table I, section C**). Increasing the threshold to 1,000 cells excluded an additional 22 cores, with a modest decrease in flag rate to 7.1%. We therefore selected 500 detected cells per section as an exploratory QC criterion for subsequent analyses.

Among the 2,624 IHC image pairs from cores passing cell-count QC, median RMS distance decreased from 8.40 to 8.05 μm following automated rigid registration. The proportion of pairs with decreased RMS distance increased from 70.8% before QC to 73.7% after QC, while the proportion remaining unflagged increased from 88.1% to 92.6% (**Table I, section C**). All 279 mIF pairs contained at least 500 detected cells per section, therefore all passed QC, with 94.3% showing decreased RMS distance and 96.4% remaining unflagged (same as unfiltered). Of interest, variation in registration performance across TMAs persisted even among pairs with abundant cell detections. In Larynx 6-2, 69 of 306 pairs (22.5%) with at least 3,000 detected cells in both sections were flagged (**Fig. 3B**). After core-level QC, Larynx 6-2 accounted for 101 of 195 flagged pairs (51.8%), despite contributing only 376 of 2,624 eligible pairs (14.3%). Flag rates ranged from 2.8% to 6.6% across the remaining five IHC arrays.

## D. *Variation in registration performance within tissue cores*

To assess within-core variation in registration performance, we quantified the number of flagged stains per fully scored IHC core (0-4) before and after cell-count QC. We examined stain-specific flag rates and the distribution of cores with single or multiple flagged stains across TMAs. For example, in laryngeal core 3-2 A2 (**Fig. 1D**; also labeled in **Fig. 3A**), RMS distance increased from 6.77 to 297.26 μm for CD8, with 48.6% of CD8 cell centroids falling outside the H&E reference field following registration. In the same core, RMS distance for β-catenin remained largely unchanged (6.095 to 6.075 μm, ΔRMS = −0.02 μm; **Fig. 1D**). Among 656 fully scored IHC cores passing cell-count QC (**Table I, section C**), 131 (20.0%) had at least one flagged stain. Among these, 97 (74.0%) had only one. Stain-specific flag rates ranged from 5.5% for β-catenin to 10.2% for CD8 (**Table I, section C**). Of the 34 cores with multiple flagged stains, 28 (82.4%) were from Larynx 6-2, including all 10 cores with four flagged stains. These findings highlight the utility of pairwise assessment in directing manual review to individual stains while identifying potential array-level sources of registration discrepancies.

### *E. Landmark refinement in paired mIF images*

We designed an interactive component (LUMINA-viewer) to enable user-specified inspection and re-alignment, which includes importing image pairs, selecting landmark anchor points, and export newly registered JSON files for comparison with those of automated process. 19 mIF pairs of high RMS distances were selected this evaluation, and up to six landmarks were selected per image pair. Landmark-based registration yielded lower RMS distances than automated registration in 16 (84.2%) and higher distances in three (**Fig. 4**).

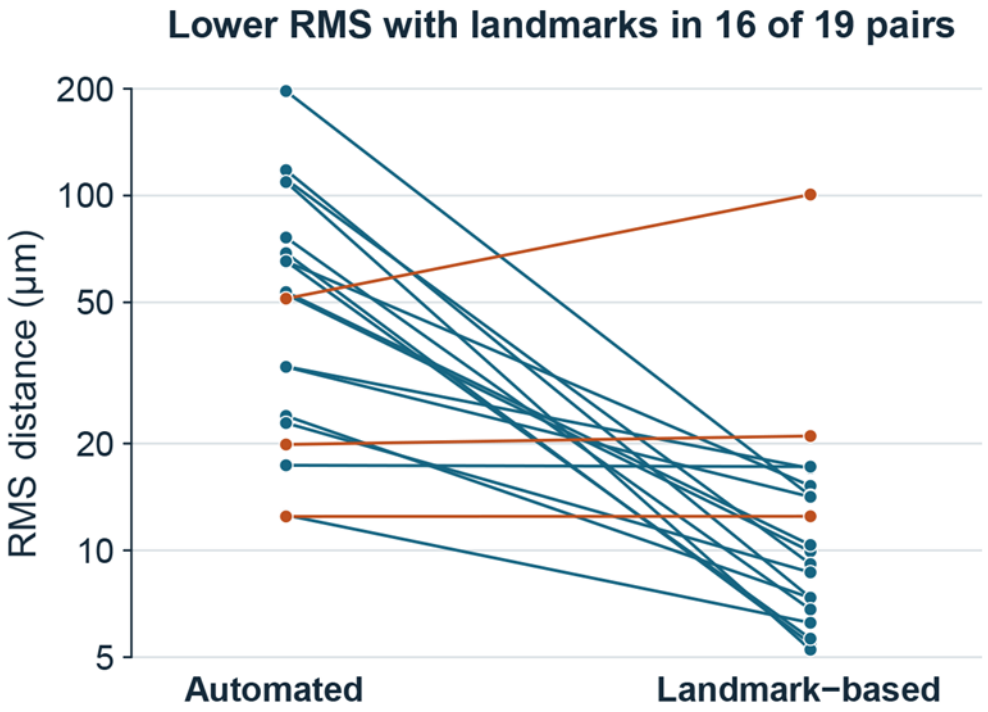

**Fig. 4. Retrospective comparison of automated and landmark-based registration in mIF image pairs**. Each line connects the automated and manual RMS distances for one selected pair. Blue indicates deceased RMS upon landmark-based registration; orange indicates opposite direction.

## IV. DISCUSSION

In this study, we demonstrated the application of LUMINA for automated registration and quantitative evaluation of serial tissue sections across two independent human head and neck TMA collections. Following cell-count QC, 96.4% of mIF and 92.6% of IHC image pairs remained unflagged. These findings highlight the importance of evaluating individual registrations before transferring regions or comparing marker distributions across serial sections. Excluding an entire core because of a single misaligned section may result in unnecessary loss of spatial information from other stains.

Registration of serial tissue sections has been increasingly used to expand the number of markers that can be evaluated within a tissue specimen [1]. Previous studies have established approaches for automated whole-slide registration and quantitative assessment of alignment using anatomical landmarks or matched image features [2,3]. In high-throughput TMA studies, each core may contribute multiple independent registrations, making visual inspection of every image pair labor-intensive. LUMINA leverages cell coordinates generated during routine image analysis to systematically evaluate spatial correspondence and prioritize individual registrations for expert review and refinement.

Our findings further suggest that cell abundance and registration performance should be evaluated jointly. The 68 fully scored IHC cores excluded by the 500-cell criterion accounted for 43.6% of flagged pairs. However, restricting review to pairs with fewer than 500 detected cells would have missed 200 IHC and all 10 mIF flags. Furthermore, multiple flagged stains were concentrated in a single TMA, suggesting that array-specific factors may also contribute to registration discrepancies. In our manual inspection of RMS-high mIF cores from automated process, landmark-based registration yielded lower RMS distances in 16 of 19 pairs. The higher distances observed in the remaining three cases underscore the importance of potentially challenging cases remaining after manual intervention. A small $\Delta$RMS may also reflect persistent misalignment present at baseline. Both QC thresholds were exploratory, and tissue loss was not visually adjudicated. The retrospective landmark-based analysis involved limited number of samples. Future studies incorporating blinded assessment by multiple reviewers and independent anatomical landmarks will be needed to establish the accuracy of automated flagging and the effectiveness of interactive refinement.

## V. CONCLUSION

We demonstrate the utility of LUMINA for scalable spatial profiling of human TMAs across two independent head and neck tissue collections encompassing 3,222 image pairs. By integrating automated registration with quantitative assessment and interactive refinement, LUMINA enables investigators to prioritize individual sections for manual review while preserving the efficiency of batch processing. This approach provides a practical framework for integrating complementary molecular and cellular measurements across serial tissue sections while mitigating the risk of interpreting spatial misalignment.

## ACKNOWLEDGMENT

We thank the University of Pittsburgh Head and Neck Cancer SPORE teams, Translational Oncologic Pathology, Cancer Bioinformatics, and F. Mu at the Center for Research Computing and Data. Work was supported partially by NIH R01DE031729, P30CA047904, S10OD028483, ALA IA-1273956, LCRF (R.B.). LUMINA is freely available at https://github.com/AivaraX-AI/LUMINA. Authors used ChatGPT 6.3 Astra Pro (OpenAI) to assist with code adaptation, documentation, and manuscript editing. ChatGPT 6.3 Astra Pro also generated the HTML viewer from existing Python scripts.